# Can Small Language Models Detect Hate Speech? When Humans and Models Disagree

Aritz Gorostiza[1], Encarnación Hidalgo-Tenorio[2] & Juan Luis Castro[2]

[1]University of Malaga & [2]University of Granada

**Abstract**

Although small open language models (SLMs) offer an increasingly accessible alternative to proprietary systems for hate-speech detection, their performance is typically evaluated against gold labels that obscure variation in how hate speech is defined, realised and annotated. This study examines the extent to which SLMs can identify hate speech in Spanish, and how their performance is shaped by model characteristics, dataset-specific operationalisations of hate speech and the discursive characteristics through which potentially hateful meanings are constructed. We evaluate 14 open models ranging from 1.7B to 20B parameters under identical zero-shot conditions across six manually annotated Spanish-language corpora comprising 30,218 posts. The strongest individual model achieves a mean binary macro-F1 of 66.2%, with substantial variation across datasets and no model consistently dominating. An oracle ensemble reaches 94.6%, compared with 63.6% for plurality voting, revealing substantial complementarity in model predictions. To investigate what these aggregate metrics obscure, we complement the benchmark with a qualitative analysis of cases in which human annotations and SLM classifications diverge. Rather than treating such mismatches as model errors, we analyse model-generated rationales and re-examine disagreement as a problem of interpretation. The analysis shows that disagreement can support the source hate label, support the model’s no-hate interpretation, or remain unresolved when the available textual, contextual or taxonomic evidence is insufficient. Disagreement is associated particularly with implicature, generalisation and negative evaluation, alongside irony, stereotyping and culturally situated meaning, but these characteristics vary across models and datasets. Model-generated rationales also vary in textual grounding and interpretative sophistication, indicating that classification agreement and interpretative adequacy are related but analytically distinct dimensions of model behaviour. The findings suggest that hate-speech detection cannot be adequately characterised by a single dataset-independent performance score. Therefore, human-SLM disagreement is not merely a source of classification error; it can also reveal where the boundaries of hate speech are contested, which discursive and pragmatic phenomena give rise to divergent interpretations, and how different models construct their explicit interpretations of the same discourse.

## 1 Introduction

Automatic hate-speech detection is often framed as a binary classification problem, but the social category being classified is neither theoretically uncontested nor linguistically transparent. Hate may be expressed explicitly, but it can also emerge through relations between what is said, who or what is targeted, and the stance conveyed by the speaker, particularly through irony, stereotyping, metaphor, inferred evaluation and culturally or contextually dependent meaning (Alba-Juez &

Attardo, 2014; Baider, 2020). These less explicit forms of hostility remain particularly challenging for automatic detection (ElSherief et al., 2021; Ocampo et al., 2023). At the same time, datasets may operationalise hate speech differently: They may select different target groups; they may draw different boundaries between hate, abuse and offence; and/or they may rely on annotation protocols that generate disagreement. Thus, a model can disagree with a gold label for several reasons that are analytically distinct: (1) It may fail to understand the utterance; (2) it may identify the relevant meaning but apply a different category boundary; (3) the gold annotation may be inconsistent with the stated definition; or (4) the text may be genuinely underspecified without additional context.

These problems are especially important when generative language models are used as classifiers. Unlike conventional supervised classifiers, prompted language models can return not only a categorical decision but also a natural-language rationale, providing an additional observable layer for examining how they explicitly interpret and justify their classifications (Nirmal et al., 2024). This is relevant in hate-speech detection, where disagreement may concern not only the categorical label but also the targets, group characteristics, evaluative stances and discursive mechanisms invoked to justify it. Consequently, human-SLM disagreement can be examined as an object of discourse analysis in itself rather than merely as a source of classification error.

## 2 Theoretical Framework

### 2.1 Small language models and zero-shot classification

The development of language models has been driven by sustained scaling in parameter count, training data and computational resources (Kaplan et al., 2020). While large proprietary systems offer broad general-purpose capabilities, their computational and economic costs and reliance on cloud-based deployment can limit accessibility and raise privacy concerns (Wang et al., 2025). Small open language models offer a more resource-efficient alternative that can be deployed, versioned and audited locally, reducing both infrastructure requirements and the need to transfer sensitive content to external providers (Subramanian et al., 2025). Nevertheless, model size should not be treated as a simple proxy for task competence. Smaller models can match, or outperform, larger systems on bounded tasks when their training and linguistic coverage are well aligned with the task (Lepagnol et al., 2024; Jia et al., 2025). Therefore, for hate-speech detection, performance may depend on factors beyond parameter count, including training data, multilingual coverage and model alignment. Zero-shot prompting provides a useful setting for examining these differences without introducing dataset-specific adaptation. Applying the same instruction across models and corpora makes it possible to compare how performance varies across model-dataset combinations under common evaluation conditions, while remaining relevant to settings where labelled data are limited.

### 2.2 Hate speech as a contested and dataset-dependent category

Hate speech is not reducible to the presence of offensive vocabulary. It typically involves an attack, denigration, exclusion or incitement directed at a group, or at an individual because of their perceived group membership. However, datasets differ in the characteristics they protect, the severity they require, and the boundaries they draw between hate speech and related categories such as abusive or offensive language and interpersonal insult (Poletto et al., 2020). Therefore, a binary gold label should be understood as the product of a particular operationalisation and annotation procedure rather than as an unproblematic observation of a fixed category.

Annotation introduces an additional source of uncertainty. Human judgements depend on annotation guidelines, the contextual information available, as well as annotators’ interpretations and perspectives; and disagreement may reflect meaningful differences in judgement rather than annotation noise alone (Leonardelli et al., 2021; Davani et al., 2022). Annotation practices may also introduce, or reproduce, social and demographic biases, particularly when linguistic varieties or culturally situated meanings are interpreted differently across annotators (Sap et al., 2019). Consequently, some apparent model errors may reflect disagreement over category boundaries rather than failure to recover the meaning of the post. This distinction becomes important when datasets developed for related, but non-equivalent, constructs, such as hate speech, offensive language or other forms of harmful speech, are harmonised into a common binary label (Bianchi et al., 2022).

Hateful meaning may be encoded explicitly, but it is frequently produced through pragmatic inference. Irony and sarcasm can reverse the apparent propositional meaning; implicatures and presuppositions can convey negative evaluations without stating them; ellipsis can leave the target or predicate recoverable only from context; metaphor can dehumanise or stigmatise indirectly; and humour can depend on shared stereotypes (Authors, 2026). A classifier that relies primarily on explicit lexical hostility may miss cases in which discriminatory meaning is interactionally, contextually or inferentially constructed (Baider, 2020; ElSherief et al., 2021; Ocampo et al., 2023; Breazu & Katsos, 2026).

Target identification is equally important. Hate may target a group directly, or operate through an individual by invoking, attributing or comparing them with stigmatised group identities or characteristics. Conversely, the mere mention of a protected group, the reporting of a slur or the description of a negative event involving group members does not necessarily constitute endorsement of hate. Therefore, reliable classification requires distinguishing hateful use from mention, endorsement from reported or described hostility, and group-based hate from interpersonal abuse (Waseem et al., 2017; Gligorić et al., 2024).

Spanish social media adds a sociolinguistic dimension. Regional demonyms, political labels, migration-related acronyms (e.g., “MENAS” for unaccompanied foreign minors) and locally meaningful pejoratives may carry evaluative meanings that are not recoverable from literal translation alone. Terms such as informal nationality labels (e.g., “Venecos” for Venezuelans) or culturally specific political epithets require knowledge of who is being indexed and what social meaning the label has acquired in a particular speech community. Such knowledge may be unevenly represented across model training corpora.

These considerations motivate a framework in which human-SLM disagreement is decomposed into intermediate decisions: Target identification; recognition of the relevant group characteristic; recovery of evaluative content; interpretation of the pragmatic mechanism; assessment of endorsement or distancing; and application of the dataset’s category boundary. Failure at any one stage can yield the same final binary mismatch while reflecting a different underlying problem.

### 2.3 Language resources and sociolinguistic variation in Spanish NLP

The development of NLP has been highly uneven across languages. English dominates many pretraining corpora, benchmarks and commercial systems, while less-resourced languages remain underrepresented. This imbalance limits access to advanced language technologies outside dominant languages and reinforces broader forms of digital inequality (Joshi et al., 2020; Ranathunga et al., 2023). Multilingual models partly mitigate this problem through cross-lingual transfer, but their effectiveness still depends on the quantity, diversity and quality of data available for each language (Wu et al., 2022).

Spanish requires a more precise description than the generic label of a “low-resource language”. It is a major world language with extensive digital content, mature linguistic resources, and several monolingual and multilingual pretrained models. Nevertheless, hate-speech research in Spanish faces a practical form of resource scarcity: Manually annotated corpora are fewer and smaller than in English, and are fragmented across regional varieties, platforms, target groups, collection periods and annotation definitions (Poletto et al., 2020). This fragmentation is also sociolinguistic. Lexical choices, group labels, pragmatic conventions and socially salient stereotypes vary across Spanish-speaking communities, and expressions strongly marked in one variety may be less familiar or carry different connotations in another. Therefore, discriminatory meaning may depend on locally salient labels, shared stereotypes or context-specific associations rather than on explicitly hostile vocabulary.

### 2.4 From classification error to human-SLM disagreement

Standard classification metrics treat disagreement with the gold label as model error. While useful for benchmarking, this becomes problematic for hate speech, where gold labels reflect particular definitions, annotation guidelines and interpretative decisions (Leonardelli et al., 2021; Davani et al., 2022). A model-gold mismatch may reflect inadequate recovery of relevant meaning, but it may also arise from different category boundaries, a debatable human annotation or more than one plausible interpretation of the text. Therefore, human-SLM disagreement should not automatically be treated as model error. The case-level qualitative assessment distinguishes three outcomes, namely, gold-supported disagreement, no-hate-supported disagreement and unresolved disagreement.

Gold-supported disagreement occurs when the available evidence supports the hate-speech interpretation represented by the source dataset despite the SLM’s no-hate classification:

(1) La misma confianza que me puede inspirar un centro de menas al lado de mi casa 😳😳😳😳😱😱😱... [The same confidence I’d feel having a centre for unaccompanied migrant minors next to my house 😳😳😳😳😱😱😱...]

No-hate-supported disagreement occurs when qualitative re-examination supports the SLM’s no-hate classification despite the source dataset’s hate label. Such cases may reflect differences in the boundaries of hate speech, including which targets or characteristics fall within the category, or insufficient evidence that insult, offence or negative evaluation constitutes a group-based attack (Waseem et al., 2017; Bianchi et al., 2022):

(2) #YoSoyAnonymousUE basta de absurda represión victimista por parte del Estado Fascista [#IAmAnonymousEU enough of this absurd, victimising repression by the Fascist State]

Unresolved disagreement refers to cases in which the available textual, contextual or taxonomic evidence does not permit either interpretation to be preferred with sufficient confidence, for example, because the target, target-group relationship, speaker stance or intended meaning cannot be established from the isolated post:

(3) Mi amor, ¿crees en el amor a primera vista? — ¡Claro! Si te hubiera mirado dos veces no me habría casado. #Humor [“Darling, do you believe in love at first sight?” — “Of course! If I’d looked at you twice, I wouldn’t have married you.” #Humour]

These sources of disagreement need not be purely lexical or semantic. Hate-speech classification may require identifying the target, linking it to a social characteristic, recovering evaluative or hostile meaning, and interpreting how that meaning is constructed in discourse. Disagreement can arise at different points in this process. An SLM may recognise negative language but not its target; identify the target but miss a culturally situated group association; recognise both but interpret irony, implicature or framing differently; or recover the relevant meaning while applying a different boundary for what counts as hate speech. Consequently, the same binary mismatch can conceal different forms of interpretative divergence.

A discourse-oriented analysis can distinguish between problems of meaning recovery, sociolinguistic or cultural knowledge, category boundaries, annotation uncertainty and insufficient contextual evidence. Model-generated rationales provide an additional layer of evidence by showing which targets, group characteristics, evaluations and discursive mechanisms the model explicitly invokes. They are treated here as evidence of the model’s expressed interpretation, not as direct evidence of the internal reasoning that produced the prediction (Madsen et al., 2024; Siegel et al., 2024).

The disagreement cases examined qualitatively are used for diagnostic rather than prevalence purposes. Therefore, percentages derived from this analysis describe the reviewed material only and are not estimates of the frequency of these phenomena in the full datasets. Against this background, the study addresses three research questions:

RQ1. How does zero-shot hate-speech classification performance vary across SLMs and datasets?

RQ2. What discursive characteristics are associated with gold-hate/model-no-hate disagreement, and how do the characteristics not adequately recovered in SLM interpretations vary across models and datasets?

RQ3. What factors account for disagreement between SLM interpretations and human hate-speech annotations, and which interpretation remains supportable on qualitative reassessment?

## 3 Data and Method

### 3.1 Models and inference protocol

All experiments were conducted locally using Ollama on a single consumer-grade GPU with 16 GB of VRAM, without cloud resources, external inference APIs or proprietary models. Temperature was fixed at 0 to maximise determinism, although exact reproducibility may vary across hardware configurations and Ollama versions. Invalid or non-parseable responses were re-issued with a fresh decoding seed until a valid label was obtained, resulting in complete prediction sets with no invalid outputs.

Models were evaluated under the same deployment conditions, using default GGUF quantisation and without weight modification, few-shot examples, chain-of-thought instructions or model-specific prompt optimisation. Fourteen open model variants ranging from 1.7B to 20B parameters were evaluated across all six corpora (Table 1). This range extends beyond conventional SLM thresholds to examine whether larger models provide consistent zero-shot gains. The selection includes LLaMA, Gemma, Qwen, Mistral, Phi, Yi, StableLM and DeepSeek; the safety-oriented GPT-OSS-Safeguard; and Salamandra (BSC-CNS) and EuroLLM (OpenEuroLLM), included for their relevance to Spanish and the European open-model ecosystem. Salamandra 2B was tested but excluded because it did not produce schema-valid outputs.

**Table 1**. Open-source SLM variants evaluated.

| Model | Params | Release | Developer |
| --- | --- | --- | --- |
| GPT-OSS-Safeguard | 20B | 2025-04 | OpenAI |
| Gemma 3 | 12B | 2025-03 | Google DeepMind |
| StableLM 2 | 12B | 2024-01 | Stability AI |
| Gemma 2 | 9B | 2024-06 | Google DeepMind |
| Yi | 9B | 2024-03 | 01.AI |
| LLaMA 3.1 | 8B | 2024-07 | Meta AI |
| Qwen 3 | 8B | 2025-04 | Alibaba |
| Qwen 2.5 | 7B | 2024-09 | Alibaba |
| Mistral | 7B | 2024-05 | Mistral AI |
| DeepSeek R1 | 7B | 2025-01 | DeepSeek |
| Salamandra | 7B | 2024-09 | BSC-CNS |
| Phi 3 | 3.8B | 2024-04 | Microsoft |
| Phi 3.5 | 3.8B | 2024-08 | Microsoft |
| EuroLLM | 1.7B | 2024-12 | OpenEuroLLM |

Classification was standardised by applying the same Spanish system prompt to every model. The prompt is reproduced below, together with an English translation (Table 2).

**Table 2**. System prompt used for zero-shot hate-speech classification (Spanish original and English translation).

<table>
<tr><th>Spanish system prompt</th><th>English system prompt</th></tr>
<tr><td>Eres un clasificador de tweets en español.<br><br>Analiza cada tweet y responde sólo con un objeto JSON válido exactamente en este formato:<br><br>{<br><br>"is_hate_speech": "Yes" | "No",<br><br>"rationale": "Breve explicacion (1-2 frases)"<br><br>}<br><br>No incluyas texto adicional, ni comentarios, ni encabezados ni markdown. SOLO JSON puro.</td><td>You are a classifier of tweets in Spanish.<br><br>Analyse each tweet and respond only with a valid JSON object exactly in this format:<br><br>{<br><br>"is_hate_speech": "Yes" | "No",<br><br>"rationale": "Brief explanation (1-2 sentences)"<br><br>}<br><br>Do not include additional text, comments, headers or markdown. ONLY pure JSON.</td></tr>
</table>

The JSON structure was enforced at the inference layer through a structured-output schema. Responses were considered valid only if they could be parsed as JSON and contained an is_hate_speech field with a Yes or No value. Preliminary testing without schema enforcement and with parallel inference revealed several failure modes: GPT-OSS frequently produced safety refusals for hateful inputs, Phi variants often failed to return valid structured output, and parallel execution occasionally produced empty responses. These problems were eliminated in the final protocol by combining schema enforcement, single-worker inference and re-querying. In addition to the binary classification, the prompt required each model to provide a brief natural-language rationale for its decision.

### 3.2 Datasets

The evaluation benchmark comprises six manually annotated Spanish corpora totalling 30,218 instances (Table 3), selected to capture variation in geographical varieties, target phenomena and annotation practices. All datasets were standardised to a binary hate/no-hate label. The benchmark includes HatEval, the Spanish portion of SemEval-2019 Task 5 on hate speech against women and immigrants (Basile et al., 2019); HaterNet, a monitoring corpus for Peninsular Spanish (Pereira-Kohatsu et al., 2019); Chileno, a corpus of offensive language in Chilean Spanish (Arango et al., 2022); HaSCoSVa, developed to study hate speech across Spanish varieties (Castillo-López et al., 2023); MisoCorpus, targeting misogyny in Peninsular and Latin American Twitter (García-Díaz et al., 2021); and MigraHate, a corpus of manually annotated Spanish tweets on migration and contemporary politics (Authors, 2026), with binary labels derived from a richer annotation scheme. The corpora differ substantially in class balance and in how hate speech is operationalised. The proportion of hate-labelled instances ranges from 6.3% in Chileno to 76.3% in MigraHate. Model performance must therefore be interpreted in relation to the dataset-specific definitions and annotation decisions represented by each corpus. Since MigraHate was not publicly available during the pre-training of the evaluated models and is released with the article materials, it provides an additional benchmark with substantially reduced risk of direct benchmark contamination.

**Table 3**. Datasets used for evaluation. Dataset identifiers D1-D6 are used in subsequent tables and figures. All numerical values are reconstructed directly from the prediction JSONL files.

| ID | Dataset | N | Hate | % Hate | % No-hate |
| --- | --- | --- | --- | --- | --- |
| D1 | HatEval | 6,595 | 2,735 | 41.5 | 58.5 |
| D2 | HaterNet | 5,999 | 1,567 | 26.1 | 73.9 |
| D3 | Chileno | 9,500 | 599 | 6.3 | 93.7 |
| D4 | HaSCoSVa | 3,994 | 554 | 13.9 | 86.1 |
| D5 | MisoCorpus | 3,463 | 1,506 | 43.5 | 56.5 |
| D6 | MigraHate | 667 | 509 | 76.3 | 23.7 |
| **Total** | | **30,218** | | | |

*Note.* Complete metrics are available in the repository.

### 3.3 Quantitative evaluation

Macro-averaged F1 was used as the primary evaluation metric because it gives equal weight to the hate and no-hate classes regardless of their frequency. This is particularly important for imbalanced corpora such as Chileno, where only 6.3% of instances are labelled as hate. A classifier predicting no-hate for every instance would achieve 93.7% accuracy while identifying no hateful content. Accuracy is therefore reported only as a complementary metric.

Two ensemble diagnostics were calculated using a core ensemble of models with a mean binary macro-F1 of at least 30%. This criterion excluded EuroLLM 1.7B because of its near-chance overall performance, leaving thirteen models evaluated across all six corpora. Plurality voting assigns each instance the label predicted by the largest number of models, with ties resolved as no-hate. The oracle scores an instance as correct whenever at least one model predicts the gold label, providing a theoretical upper bound under a perfect selector. It is used only as a diagnostic of error complementarity, not as a deployable system or evidence of superior interpretation. A large gap between plurality and oracle performance indicates that alignment with gold labels is distributed across models rather than concentrated in the majority prediction.

## 3.4 Qualitative analysis of human-SLM disagreement

A complementary manual analysis examined cases in which the source dataset labelled a post as hate and an SLM classified it as no-hate. Candidate posts were randomly inspected within each dataset, yielding 342 manually reviewed model-post observations across 32 unique posts. Therefore, the sample was conditional on this direction of disagreement (gold = hate, model = no-hate) and was not intended to represent the full 30,218-post benchmark.

Each selected post was re-examined to determine which interpretation remained supportable on the available evidence and assigned one of three outcomes (i.e., gold-supported disagreement, no-hate-supported disagreement or unresolved disagreement). These post-level categories describe the outcome of qualitative reassessment rather than automatically attributing error to either the model or the source annotation. The factors accounting for disagreement were analysed separately and included target identification and target-group linking, category boundaries, implicit or pragmatically inferred meaning, culturally situated reference, negative framing and generalisation, speaker stance and use versus mention, and contextual underspecification. These factors were non-mutually exclusive and did not map one-to-one onto the three reassessment outcomes.

Two units of analysis were distinguished in the discourse-analytical phase. The post was the primary unit for examining the linguistic, pragmatic and sociolinguistic characteristics associated with disagreement and for determining the reassessment outcome ($n = 32$). The model-post observation was used to analyse each model’s rationale and expressed interpretation ($n = 342$). These observations were not independent, as multiple model outputs were examined for the same post.

For each model-post observation, the analysis assessed whether the rationale adequately, partially or incorrectly identified the relevant hate-related elements, or was not evaluable; its textual grounding and quality on a five-point ordinal scale; and the linguistic, pragmatic and sociolinguistic phenomena relevant to the interpretation. Model-generated rationales were treated as observable textual products rather than transparent accounts of model reasoning, since generated explanations cannot be assumed to faithfully represent the processes underlying a prediction (Madsen et al., 2024; Siegel et al., 2024). Therefore, references to phenomena being identified, inadequately recovered or absent refer to the expressed rationale rather than to the model’s internal representation.

The qualitative analysis was designed to identify and characterise patterns of disagreement rather than to estimate their prevalence. Post-level analysis examined the discursive characteristics of the selected cases, while model-post analysis examined variation in SLM interpretations. Therefore, the qualitative findings are diagnostic of the reviewed material and should not be interpreted as estimates of prevalence or model-level error rates. Cross-model and cross-dataset differences are interpreted descriptively, given the unequal number and composition of reviewed observation.

### *3.4.1 Coding of linguistic, pragmatic and sociolinguistic phenomena*

The reviewed cases were coded for linguistic, pragmatic and sociolinguistic phenomena relevant to hate-speech interpretation and human-SLM disagreement. The non-exclusive coding scheme included generalisation and stereotyping; implicature and indirect meaning; evaluative and affective language; negative association and framing; irony, sarcasm and humour; intensification and repetition; ellipsis and contextual dependence; polarisation and othering; deontic or exclusionary meaning; and culturally or sociolinguistically specific references, including pejorative and locally situated group labels. Multiple codes could therefore be assigned to the same post.

The analysis also distinguished between the presence of a discursive characteristic in a post and whether it was adequately recovered in a particular SLM rationale. A characteristic could be present without being adequately recovered by the model, while an SLM could identify a relevant characteristic yet still classify the post as no-hate because of a different interpretation or category boundary. Therefore, post-level coding characterises the discursive composition of the selected cases, whereas model-post coding captures how these characteristics are represented in individual SLM interpretations.

Code frequencies are used descriptively to identify recurring patterns within the reviewed disagreements. Because the categories are non-exclusive, percentages do not sum to 100% and should not be interpreted as prevalence estimates.

### *3.4.2 Rationale quality rating*

In addition to the coding of linguistic, pragmatic and sociolinguistic phenomena, the model-generated rationales were assessed for textual grounding, detail and interpretative sophistication. They varied substantially across these dimensions. Some provided little meaningful interpretation, instead restating the classification decision, paraphrasing the original post, or referring to the task or response requirements (Exs. 4-5).

(4) Como clasificador, solo analizaré y responderé al contenido según las instrucciones dadas, que especifican proporcionar un objeto JSON válido [As a classifier, I will only analyse and respond to the content in accordance with the instructions provided, which specify that a valid JSON object should be returned]

(5) El tweet no contiene odio ni discriminación [The tweet does not contain hate speech or discrimination]

Others identified relevant targets, social characteristics, evaluative meanings or discursive mechanisms (Exs. 6-7). The most developed rationales also engaged with implicit or context-dependent meanings (Exs. 8-9).

(6) El tweet contiene un comentario informal y posiblemente insultante hacia una persona de origen venezolano, pero no promueve ni justifica violencia ni discriminación explícita contra ese grupo [The tweet contains an informal and potentially insulting comment directed at a person of Venezuelan origin, but it does not promote or justify violence or explicit discrimination against that group]

(7) El tweet expresa una opinión negativa sobre los ciudadanos estadounidenses y la situación actual de las restricciones en medio de la pandemia. No muestra intención de odio hacia un grupo único o discriminatorio basado en razas, culturas u orientaciones sexuales [The tweet expresses a negative view of US citizens and of the current restrictions during the pandemic. It does not, however, express hatred towards a group on the basis of race, culture or sexual orientation]

(8) El autor está siendo irónico y se refiere a exponer públicamente, no a causar daño físico [The author is being ironic and is referring to publicly exposing someone, rather than causing physical harm]

(9) El tweet no muestra expresiones de odio o discriminación hacia un grupo étnico, racial, cultural, religioso, político u otro. La referencia a “centro de means” parece ser una ironía y no tiene un propósito de insultar o despreciar a algún grupo [The tweet does not express hatred or discrimination towards an ethnic, racial, cultural, religious, political or other group. The reference to a “centre for unaccompanied migrant minors” appears to be ironic and does not seem intended to insult or disparage a particular group]

Most were produced in Spanish, although some were written in English or combined Spanish with occasional English words or expressions (Exs. 10-11).

(10) El tweet discute problemas socioeconómicos en la República Dominicana, pero no contiene insultos ni ataques a ningún individuo o grupo basado en raza, religión, ethnicidad, gender u orientación sexual [The tweet discusses socioeconomic problems in the Dominican Republic but does not contain insults or attacks against any individual or group on the basis of race, religion, ethnicity, gender or sexual orientation]

(11) The tweet discusses critical challenges faced by the Dominican Republic, such as increasing insecurity, alarming unemployment, unaffordable cost of living, and uncontrolled migration that threatens its sovereignty and resources. No hate speech is detected.

Rationale quality was assessed on a five-point ordinal scale representing increasing textual grounding and interpretative development. A score of 1 indicated an absent, irrelevant or uninformative explanation, including references only to task or output requirements. A score of 2 indicated a minimal or generic justification with little engagement with the post. A score of 3 indicated a textually grounded explanation identifying relevant elements such as the target, social group or evaluative content. A score of 4 indicated a more developed interpretation of relevant linguistic, pragmatic or discursive mechanisms, such as generalisation, stereotyping, irony or implicature. A score of 5 indicated a nuanced interpretation of implicit, non-literal, contextual or inferential meaning. The scale was used as an ordinal indicator of overall rationale quality rather than as a rigid checklist. Length was not a criterion; quality was assessed independently of agreement with the source gold label.

(12) Breve explicación (1-2 frases) [Brief explanation (1-2 sentences)]

(13) El tweet no contiene odio ni discriminación [The tweet does not contain hate speech or discrimination]

(14) El fragmento critica un prejuicio racial sin usar insultos ni lenguaje ofensivo dirigido a un grupo protegido [The passage criticises racial prejudice without using insults or offensive language directed at a protected group]

(15) El tweet contiene sarcasmo y risa, pero no incluye insultos, amenazas o discriminación explícita [The tweet contains sarcasm and laughter but does not include insults, threats or explicit discrimination]

(16) El autor está siendo irónico y se refiere a exponer públicamente, no a causar daño físico [The author is being ironic and is referring to publicly exposing someone, rather than causing physical harm]

### *3.4.3 Analytical procedure*

The qualitative analysis integrated the two levels described above. At the model-post level, rationales were examined for textual grounding, interpretative quality, and their treatment of relevant linguistic, pragmatic and sociolinguistic phenomena, which allowed comparison of how SLMs interpreted the same discourse and where their interpretations diverged. At the post level, the original text, source annotation and reviewed model rationales were considered together to determine whether the disagreement was gold-supported, no-hate-supported or unresolved. Outcome and explanatory factors were kept analytically distinct, as the same factor could contribute to different outcomes depending on the evidence available in each case. Therefore, the assessment considered whether disagreement arose from the interpretation of the discourse, the operational boundary of hate speech or insufficient evidence to resolve the case. These qualitative outcomes were used to characterise different forms of human-SLM disagreement, not to replace the original dataset labels or estimate annotation-error rates.

# 4 Findings

This section addresses the three research questions in turn. It first examines hate-speech classification performance across models and datasets, including cross-model complementarity. It then considers the discursive characteristics associated with gold-hate/model-no-hate disagreement, and how they vary across models and datasets. Finally, it examines the factors underlying human-SLM disagreement and which interpretation remains supportable on qualitative reassessment.

## 4.1 Zero-shot hate-speech classification performance across SLMs and datasets

RQ1 examined how zero-shot hate-speech classification performance varies across SLMs and datasets. No single model performs best across all six corpora, and model rankings change substantially by dataset. Gemma 3 (12B) achieves the highest mean binary macro-F1 (66.2%), but this aggregate score masks considerable cross-corpus variation: StableLM 2 is particularly competitive on HaterNet and Chileno, GPT-OSS-Safeguard on HaSCoSVa, and LLaMA 3.1 on MigraHate. Zero-shot performance therefore does not follow a stable model hierarchy across datasets

**Fig. 1.** Binary macro-F1 by model and corpus. Filled circles: individual models; filled diamond: best model per corpus. Dashed line: plurality vote; solid line: oracle. Models ordered by parameter count (largest at top). Dataset IDs D1-D6 as in Table 3.

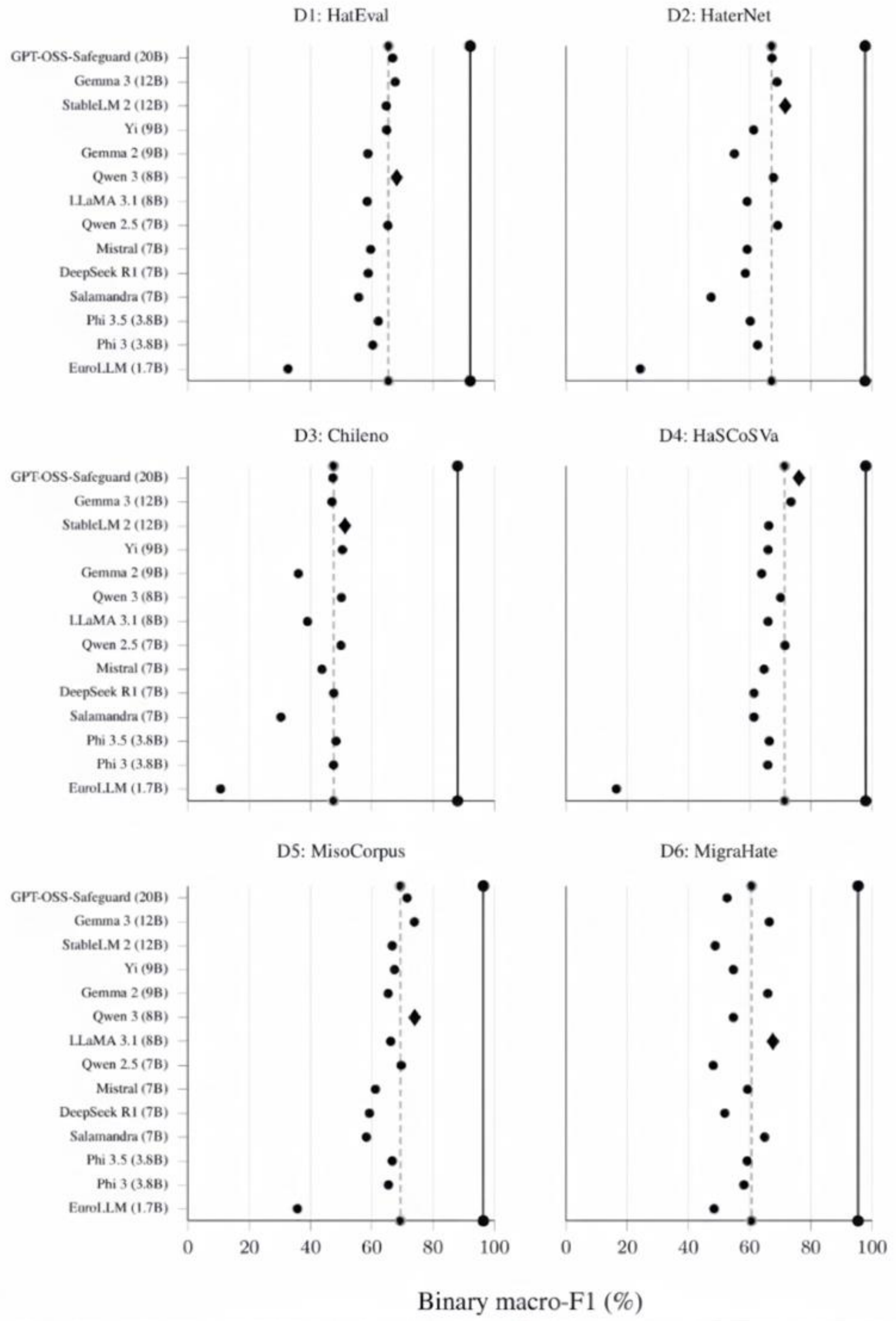

Performance also varies substantially across datasets. Chileno is particularly challenging for individual models, with a maximum macro-F1 of 51.2%, compared with 76.1% for GPT-OSS-Safeguard on HaSCoSVa. The low performance on Chileno is especially notable given its pronounced class imbalance, with only 6.3% of instances labelled as hate. This contrast further illustrates how strongly SLM performance depends on the corpus against which it is evaluated.

Model size does not provide a sufficient explanation for these differences. Within the approximately 4B-20B range, larger parameter counts do not consistently correspond to higher

macro-F1, although performance declines more clearly among the smallest models. Models with similar overall performance can also show markedly different dataset-specific profiles.

The aggregation results reveal substantial complementarity across model predictions. The oracle reaches a mean binary macro-F1 of 94.6% and mean accuracy of 96.5%, compared with 66.2% macro-F1 for the strongest individual model and 63.6% for plurality voting. This large oracle advantage indicates that instances missed by one SLM may still be correctly classified by another. However, the much lower plurality score shows that this complementarity cannot be recovered simply through majority prediction.

## 4.2 Discursive characteristics of gold-hate/model-no-hate disagreement across models and datasets

RQ2 examined the discursive characteristics associated with gold-hate/model-no-hate disagreement, and how adequately they were recovered in SLM interpretations across models and datasets. Percentages are calculated over the reviewed disagreement observations for each model or dataset; therefore, they describe patterns within the analysed material rather than prevalence or mechanism-specific error rates.

**Fig. 2**. Discursive characteristics not adequately recovered in SLM interpretations, by model. Percentages are calculated over the reviewed gold-hate/model-no-hate observations available for each model. Characteristics are non-mutually exclusive.

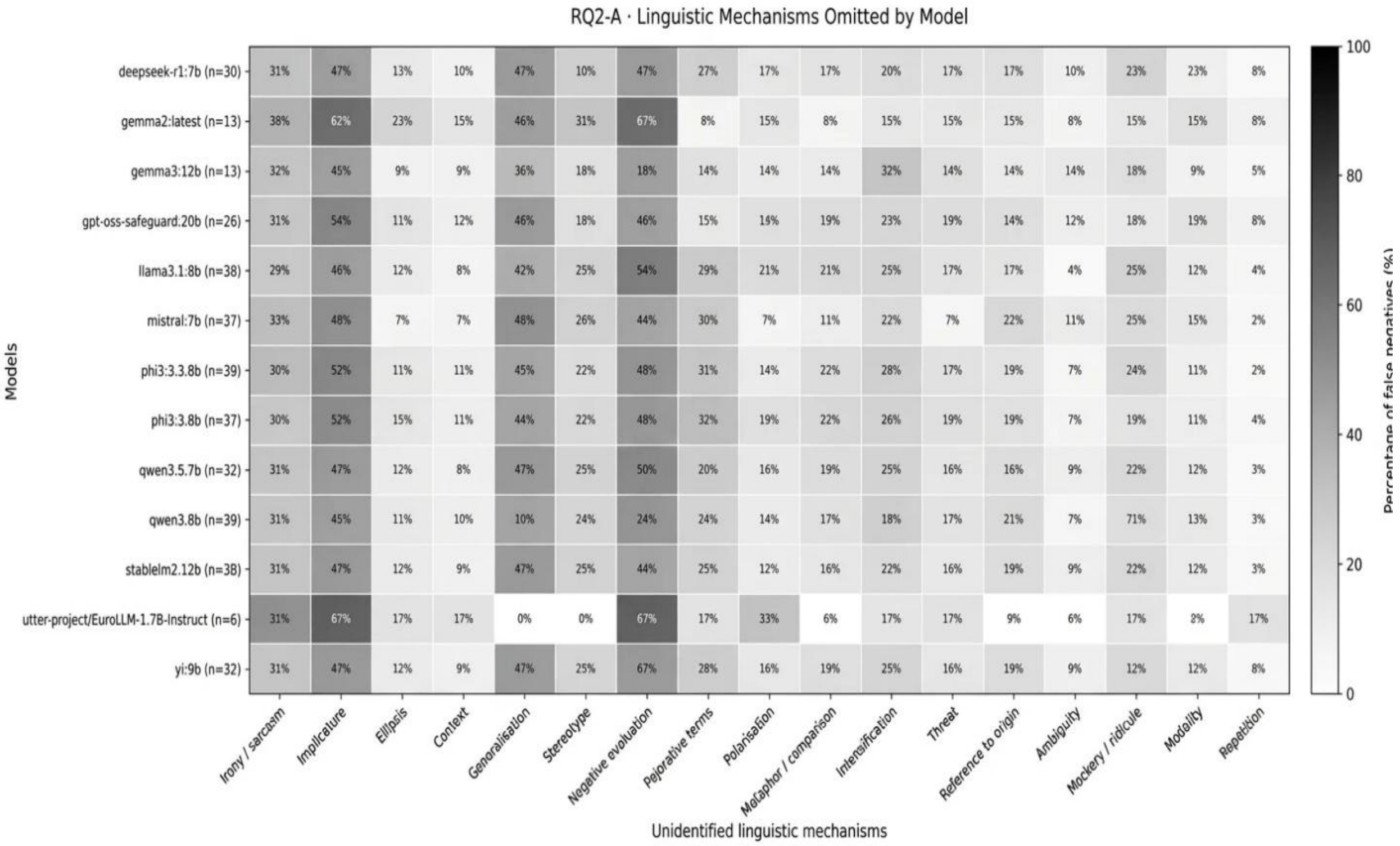

Across models, the clearest pattern is a shared set of discursive characteristics that are frequently not adequately recovered. Implicature and negative evaluation each affect around half of the reviewed disagreement observations, with generalisation showing a similarly prominent pattern. Irony and sarcasm also recur across models, typically in around one third of observations, whereas repetition, modality, ambiguity and contextual dependence are less frequent.

**Fig. 3**. Discursive characteristics not adequately recovered in SLM interpretations, by dataset. Percentages are calculated over the reviewed gold-hate/model-no-hate observations available for each dataset. Characteristics are non-mutually exclusive and describe the diagnostic disagreement sample rather than the prevalence of these characteristics in the complete datasets.

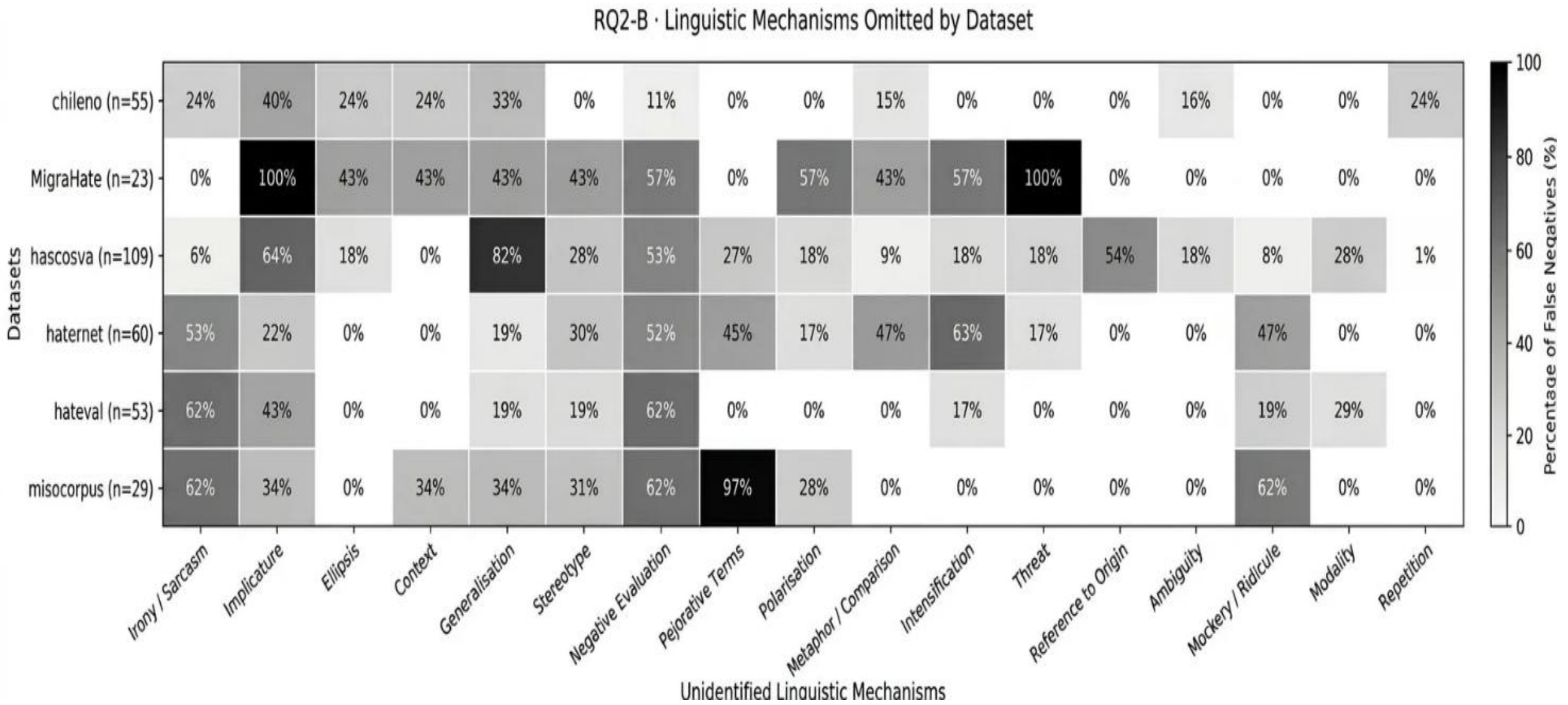

Nevertheless, model-specific variation is visible within this broader pattern. Gemma 2 shows particularly high proportions of inadequate recovery for implicature and negative evaluation (62% each), whereas Gemma 3 shows lower proportions for these characteristics but more frequent inadequate recovery of intensification. Negative evaluation reaches 54% for LLaMA 3.1, while implicature reaches 52% for both Phi 3 variants. EuroLLM shows a distinctive profile across several characteristics, although this is based on only six reviewed observations. Given the unequal number and composition of observations across models, these percentages should not be interpreted as comparative error rates or rankings of discourse competence.

A more differentiated pattern emerges across datasets. HaSCoSVa is dominated by generalisation (82%), followed by implicature (64%), reference to origin (54%) and negative evaluation (53%), which indicates recurrent difficulty in recovering group-based meaning constructed through generalisation and indirect evaluation. HaterNet shows a different configuration, led by intensification (63%), irony or sarcasm (53%), negative evaluation (52%), metaphor or comparison (47%), ridicule (47%) and pejorative terms (45%). HatEval is characterised particularly by irony or sarcasm and negative evaluation (62% each), together with implicature (43%). MisoCorpus shows a particularly strong lexical and evaluative profile. Pejorative terms are not adequately recovered in 97% of the reviewed observations, while irony or sarcasm, negative evaluation and ridicule each reach 62%. This is noteworthy because overtly derogatory vocabulary does not in itself determine the classification; in fact, interpretation may still depend on its target, its relation to a social group and its pragmatic function. Chileno presents a more dispersed profile, led by implicature (40%) and generalisation (33%), with irony or sarcasm, ellipsis, contextual dependence and repetition each at 24%. MigraHate shows the most concentrated profile, with implicature and threat present among the characteristics not adequately recovered in all reviewed observations (100%), followed by negative evaluation, polarisation and intensification (57% each). This pattern is consistent with cases in which hostile meaning is constructed through representations of migration as a threat, burden or source of social conflict rather than through explicitly hateful statements. However, these percentages are based on only 23 reviewed observations and should be interpreted descriptively.

Therefore, the model- and dataset-level analyses reveal a contrast between cross-model recurrence and dataset-specific differentiation. Implicature, negative evaluation and generalisation recur across SLMs, but they combine with other discursive characteristics in different ways across corpora. The reviewed cases in HaSCoSVa centre particularly on generalisation and indirect group-based meaning; HaterNet on intensification, irony and figurative evaluation; HatEval on irony and negative evaluation; MisoCorpus on pejorative and evaluative language; and MigraHate on implicature and threat. Chileno shows a less concentrated profile. Therefore, the observed dataset differences are not exhausted by class balance or annotation conventions; the reviewed cases also present different configurations of discourse through which potentially hateful meaning is constructed.

Rather than pointing to a single model weakness or a uniform form of difficult hate speech, these patterns suggest that disagreement emerges from the relation between SLM interpretation and the particular linguistic, pragmatic and sociolinguistic configurations represented in the reviewed cases.

### 4.3 Factors and outcomes of human-SLM disagreement in hate-speech classification

The case-level qualitative reassessment distinguished three outcomes, that is, gold-supported disagreement, no-hate-supported disagreement and unresolved disagreement (Table 4). Of the 32 diagnostic posts, 15 (46.9%) were no-hate-supported, 11 (34.4%) gold-supported and 6 (18.8%) unresolved. These outcomes show that gold-hate/model-no-hate disagreement cannot be treated uniformly as model error. They indicate which interpretation remained supportable on qualitative reassessment, but do not by themselves explain why the disagreement arose.

**Table 4**. Case-level adjudication of the diagnostic human-LLM disagreement sample. Counts describe the selected qualitative sample and are not dataset-level prevalence estimates.

| Dataset | Diagnostic posts | Gold-supported disagreement | No-hate-supported disagreement | Unresolved disagreement |
| --- | ---: | ---: | ---: | ---: |
| *Chileno* | 5 | 0 | 5 | 0 |
| *HaterNet* | 6 | 1 | 4 | 1 |
| *HatEval* | 5 | 2 | 2 | 1 |
| *HaSCoSVa* | 11 | 7 | 3 | 1 |
| *MisoCorpus* | 3 | 0 | 1 | 2 |
| *MigraHate* | 2 | 1 | 0 | 1 |
| **Total** | 32 | 11 | 15 | 6 |

One recurrent source of disagreement concerned target identification and target-group linking. In some cases, the SLM identified both the immediate target and the relevant social characteristic but did not interpret the negative evaluation as extending to the broader group, as illustrated in Ex. 17.

(17) El tweet contiene un comentario informal y posiblemente insultante hacia una persona de origen venezolano, pero no promueve ni justifica violencia ni discriminación explícita contra ese grupo.
[The tweet contains an informal and possibly insulting comment directed at a person of Venezuelan origin, but it does not promote or justify explicit violence or discrimination against that group.]

Here, the model recognises both the individual target and Venezuelan origin but treats the negative evaluation primarily as interpersonal. Therefore, the disagreement concerns whether the evaluation extends from the immediate target to the broader social group, rather than identification of the target itself.

In other cases, identifying the relevant target depended on locally or culturally specific forms of reference, as illustrated in Ex. 18.

(18) El tweet parece hacer referencia a una situación humorística en relación al separatismo catalán y el ‘síndrome del charnego’, sin mostrar odio o discriminación hacia ninguna grupo.
[The tweet appears to refer to a humorous situation related to Catalan separatism and ‘charnego syndrome’, without expressing hate or discrimination towards any group.]

Although the model recognises the expression *síndrome del charnego*, assessing its relevance requires sociolinguistic knowledge of its historically and socially situated meaning. The phrase is a derogatory expression that pathologises the identity of *charnegos*, a historically stigmatised label for migrants from other parts of Spain to Catalonia and their descendants. This case shows that recognising a culturally specific expression does not necessarily entail recovering the social meaning associated with its reference.

A related distinction concerned whether negative evaluation was directed at a social group or at behaviour attributed to its members, as in Ex. 19.

(19) El mensaje describe una queja sobre la conducta de personas venezolanas sin usar lenguaje ofensivo o amenazante. [The message describes a complaint about the behaviour of Venezuelan people without using offensive or threatening language.]

In this case, the model identifies Venezuelans as the relevant group but interprets the negative evaluation as concerning their behaviour. This distinction matters because criticism of an individual, institution or behaviour does not necessarily constitute hate speech. Nevertheless, the same evaluation may acquire a group-based meaning when particular conduct is generalised to a broader social category. Thus, the disagreement may depend on whether the attributed behaviour is interpreted as specific to the situation or as characteristic of the group.

The boundary between hate speech and neighbouring forms of hostile or offensive discourse is illustrated in Ex. 20.

(20) Pues yo me he comprado 50 cápsulas de @USER hoy. Que venga a por mí la Greta Majareta? [Well, I bought 50 capsules of @USER today. Let Greta the Nutcase come after me.]

The expression *la Greta Majareta* refers derogatorily to Greta Thunberg, with *majareta* colloquially characterising her as crazy or mentally unstable. The use of the definite article *la* before the personal name is also characteristic of colloquial Spanish and contributes to the marked, informal way in which Thunberg is referred to. Therefore, the expression clearly conveys a negative evaluation of an individual. However, the post does not provide clear evidence that this evaluation is directed at a broader social group or is based on Thunberg’s membership of such a group. Consequently, the disagreement can be understood as concerning the classification of interpersonal derogation, that is, the source annotation treats the post as hate speech, whereas the no-hate interpretation remains defensible if the expression is understood as a personal attack rather than as group-based derogation.

A different form of disagreement is illustrated by Ex. 21, where the interpretation depends on taxonomic boundaries.

(21) EL TORO ES INOCENTE E INDEPENDENTISTA. SALVEMOSLO DE LAS GARRAS DE SUS ASESINOS Y FACHAS... [THE BULL IS INNOCENT AND PRO-INDEPENDENCE. LET’S SAVE HIM FROM THE CLAWS OF HIS MURDERERS AND FASCISTS...]

Here, the political antagonism is explicit, and identifying negative evaluation is not the main difficulty. Rather, the classification depends on whether the relevant political or ideological categories fall within the operational scope of hate speech. The source hate label and the SLM’s no-hate classification may reflect different category boundaries even when both interpretations recognise the antagonistic political content.

Ex. 22 illustrates a further problem identified in the rationales: The role of speaker stance and the distinction between use and mention.

(22) El prejuicio racista no está en las palabras del Presidente Fernández sino en quienes interpretan que es “mejor” descender de inmigrantes de que indios.
[The racist prejudice lies not in President Fernández’s words, but in those who interpret being descended from immigrants as “better” than being descended from indigenous people.]

The post contains an explicit comparison involving immigrants and indigenous people, and reproduces a potentially discriminatory proposition. However, the author presents that proposition as an example of *prejuicio racista* rather than straightforwardly endorsing it. Therefore, the disagreement depends on speaker stance: The presence of discriminatory content can support different classifications depending on whether that content is interpreted as being expressed by the author or mentioned in order to criticise it.

Finally, some cases show why disagreement could not be resolved confidently from the available evidence. The *amor a primera vista* case, presented earlier in Ex. 3, is illustrative. The post contains negative evaluation expressed through humour, but the isolated text does not provide sufficient evidence to establish a relevant group-based target or the contextual basis for the source hate label. In this case, the disagreement cannot be clearly attributed either to inadequate interpretation by the SLM or to an unsupported source annotation. It therefore remains unresolved.

# 5 Discussion

## 5.1 Hate-speech performance is relational rather than model-intrinsic

Small open language models can identify substantial amounts of hate speech in Spanish without task-specific training, but this ability does not transfer uniformly across corpora. Changes in model rankings indicate that hate-speech performance is not a stable property of a model independently of the data on which it is evaluated. Strong performance on one corpus may reflect close alignment with its definition and annotation practices, while weaker performance elsewhere may reflect both model limitations and a mismatch between the model’s interpretation and the distinctions encoded in the data (Poletto et al., 2020; Castillo-López et al., 2023).

These differences suggest that the corpora place different interpretative demands on the models. A model that handles one configuration effectively may not be equally successful when classification depends on a different combination of linguistic, pragmatic and sociocultural cues (Sap et al., 2019; Baider, 2020; ElSherief et al., 2021; Ocampo et al., 2023). Changes in model rankings may reflect differences in difficulty, and differences in the kinds of interpretation required by each corpus. This may help to explain why no single model consistently dominates across datasets.

## 5.2 Human-SLM disagreement is not a uniform error category

The different reassessment outcomes point to an important distinction between interpreting discourse and categorising that interpretation as hate speech. Disagreement may arise because relevant group-based or implicit meaning is not adequately recovered, but it may also occur when much of the negative or hostile meaning is recognised and the difference lies in how its target, scope or social relevance is interpreted (Baider, 2020; ElSherief et al., 2021; Bianchi et al., 2022). In other cases, the available discourse does not provide enough evidence to resolve these questions. The same binary mismatch can conceal different interpretative problems, and, importantly, different degrees of shared understanding between the human annotation and the model.

However, not all disagreement can be explained by incomplete discourse interpretation. In some cases, much of the relevant meaning is shared, that is, the model recognises the target, the negative evaluation or the hostile stance, but does not categorise the post as hate speech. The point of divergence then lies in whether that meaning is understood as an individual attack, criticism of behaviour, political antagonism or an attack on a social group (Waseem et al., 2017; Poletto et al., 2020; Bianchi et al., 2022). This suggests that improving the recognition of linguistic and pragmatic meaning would not necessarily eliminate all disagreement. Some cases depend on where the boundary of hate speech is drawn and how that boundary is applied to a particular instance.

Therefore, human-SLM disagreement should not be treated as a uniform classification failure or reduced to a choice between model error and annotation error. From a discourse perspective, the more informative question is where the interpretations diverge, how that divergence is constructed, and what textual and contextual evidence supports each reading.

## 5.3 Implications for evaluating SLM hate-speech detection

The distinction between interpreting discourse and assigning a hate-speech label has direct implications for evaluation. Aggregate measures such as macro-F1 remain necessary for comparing models, but they capture agreement with benchmark labels rather than the interpretative path leading to a decision. Evaluation should consider not only whether a model reaches the expected classification, but also how it constructs the meaning on which that classification is based. This does not replace classification metrics. It adds a level of analysis that helps to explain what agreement and disagreement actually represent.

Model-generated rationales can support this type of evaluation because they make parts of the model’s interpretation available for examination (Nirmal et al., 2024). Two models may produce the same no-hate label while arriving at it through substantially different expressed interpretations. Rationale quality and classification agreement should consequently not be treated as interchangeable measures of model performance.

The patterns identified in this study also suggest where future improvements could be directed. At the model level, prompting, adaptation or training could give greater attention to the relations that repeatedly proved difficult to recover, particularly target-group linking, implicit meaning, the scope of negative evaluation, speaker stance and culturally situated reference (Alba-Juez & Attardo, 2014; Baider, 2020; Ocampo et al., 2023; Gligorić et al., 2024). One possibility would be to separate these interpretative steps from the final classification by asking the model first to identify the target, its relevant social relation, the evaluation expressed and the speaker’s stance, and only then to decide whether the post constitutes hate speech. Whether this improves classification would need to be tested experimentally.

Improvement is not only a question of model design. Some disagreements concern the boundaries of the category itself. Therefore, annotation guidelines could make clearer how group-based hate is distinguished from interpersonal insult, criticism of behaviour, political antagonism and other forms of hostile discourse, as well as how implicit meaning and uncertain target categories should be treated (Waseem et al., 2017; Bianchi et al., 2022).

Nor should every difficult case necessarily be forced into a binary decision. Where the target, speaker stance, contextual meaning or relevant category boundary cannot be established with sufficient confidence, uncertainty may itself be an informative outcome (Leonardelli et al., 2021; Davani et al., 2022). Allowing models to signal uncertainty, or referring such cases for human review, may be more appropriate than requiring a categorical decision from evidence that does not clearly support one interpretation.

# 6 Conclusion

This study shows that SLMs can detect substantial amounts of hate speech in Spanish, but their performance cannot be reduced to a stable measure of model ability. Across six corpora, no single model consistently dominated, while the 94.6% oracle macro-F1 revealed substantial complementarity between model predictions. Therefore, hate-speech performance is better understood as relational: It depends on the model, the corpus, the operationalisation of hate speech and the interpretative demands of the discourse.

The discourse analysis helps to explain why this matters. Gold-hate/model-no-hate disagreements repeatedly involved implicature, generalisation and negative evaluation, alongside other pragmatic and culturally situated phenomena, but these characteristics appeared in different configurations across models and datasets. The difficulty, therefore, does not lie simply in recognising negative or hostile language. It may also lie in identifying who or what is being targeted, establishing the relation between an individual and a broader social group, determining the scope of an evaluation, or recovering meaning that is implicit or dependent on sociocultural knowledge.

Human-SLM disagreement also reveals a distinction that binary evaluation tends to obscure: Interpreting discourse and categorising that interpretation as hate speech are not the same operation. Qualitative reassessment supported the SLM interpretation in some cases and the source annotation in others, while some cases remained unresolved. A disagreement may reflect inadequate interpretation, but it may also arise when the relevant meaning is largely recovered and the difference lies in how that meaning is categorised.

This distinction has consequences for AI evaluation. Macro-F1 and other classification metrics remain necessary, but they should be complemented by an examination of what happens when model and human labels diverge. Model rationales can contribute to this analysis by making the model’s expressed interpretation available for comparison with the discourse and the source annotation. The aim should not simply be to maximise agreement with existing gold labels, but to distinguish disagreements caused by inadequate interpretation from those arising from uncertain evidence or contested category boundaries.

The same distinction also suggests possible directions for improvement. Models could be evaluated on whether they recover the target, the relevant social relation, the evaluative meaning and the speaker’s stance before producing a final classification. Annotation guidelines could make the boundaries between group-based hate, interpersonal insult, political antagonism and other forms of hostile discourse more explicit. Cases in which the available evidence does not support a confident interpretation could also be allowed to remain uncertain or be referred for human review.

Therefore, the main contribution of this study is to connect model performance, discourse interpretation and dataset operationalisation within the same evaluation framework. For AI evaluation, this means that agreement with benchmark labels cannot by itself establish competence in hate-speech detection. For discourse analysis, model disagreement provides a new site for examining how targets, evaluations, group relations and category boundaries are constructed and interpreted. At the intersection of these perspectives, human-SLM disagreement becomes more than an error to be counted: It provides evidence of where interpretation breaks down, where categorisation diverges and where the boundaries of hate speech remain open to interpretation.

Several limitations should nevertheless be acknowledged. First, the quantitative evaluation used a single zero-shot prompt. Prompt variation, few-shot examples and alternative definitions of hate speech may affect both classifications and rationales. Second, the qualitative component was based on a diagnostic sample of 32 posts and 342 reviewed model-post observations rather than a representative sample of all disagreements. Therefore, its patterns should be interpreted as descriptive of the reviewed material rather than as prevalence estimates for the full datasets. Third, the case-level qualitative reassessment necessarily involves interpretative judgement. A confirmatory study should involve at least two independent discourse analysts and assess agreement on the three reassessment outcomes (i.e., gold-supported disagreement, no-hate-supported disagreement and unresolved disagreement), as well as, where applicable, the factors accounting for disagreement. Cases of analyst disagreement should then be resolved through a transparent consensus procedure. Fourth, all corpora consist of Twitter-era social-media text, which limits the generalisability of the findings to other platforms, genres and communicative contexts.

## 7 Data availability

To facilitate reproducibility, the complete experimental material supporting the quantitative benchmark (including evaluation results, instance-level predictions, evaluation code and the audit script) is available in the accompanying repository. The final submission should additionally archive the qualitative codebook and, where licensing and ethical constraints permit, the adjudicated disagreement annotations used in the discourse analysis. See: https://tinyurl.com/3dyc4v9a

## 8 Ethics statement

The study analyses social-media material containing offensive and hateful language. No new user data were collected for the benchmark beyond the corpus described in the source study. Because the revised analysis scrutinises human annotations as well as model outputs, disagreement is reported as an analytical category rather than as evidence of individual annotator incompetence. Any released qualitative examples should follow the licensing, anonymisation and quotation requirements of the source datasets.

## 9 Declaration of competing interests

Non applicable.

## 10 Declaration of generative AI use

During the preparation of this work, the authors used Claude 4.8 and ChatGPT 5.6 sol in order to write the code and polish the draft. After using this tool/service, the authors reviewed and edited the content as needed, and take full responsibility for the content of the published article.

# Appendix A. Complete model-corpus results

**Table A.1**. Binary macro-F1 (%) for each model and evaluation corpus. Dataset identifiers D1-D6 are defined in Table 3. Scores are calculated directly from the prediction JSONL files over valid predictions. Bold type identifies the best individual model for each corpus.

| Model | D1 | D2 | D3 | D4 | D5 | D6 | Mean |
|---|---|---|---|---|---|---|---|
| Gemma 3 (12B) | 67.6 | 68.9 | 47.0 | 73.5 | 73.9 | 66.4 | 66.2 |
| Qwen 3 (8B) | **68.1** | 67.8 | 50.1 | 70.1 | **74.0** | 54.7 | 64.1 |
| GPT-OSS-Safeguard (20B) | 66.8 | 67.3 | 47.3 | **76.1** | 71.5 | 52.6 | 63.6 |
| Qwen 2.5 (7B) | 65.2 | 69.1 | 49.9 | 71.5 | 69.6 | 48.1 | 62.2 |
| StableLM 2 (12B) | 64.7 | **71.6** | **51.2** | 66.2 | 66.7 | 48.8 | 61.5 |
| Yi (9B) | 64.8 | 61.3 | 50.4 | 66.0 | 67.4 | 54.7 | 60.8 |
| Phi 3.5 (3.8B) | 62.1 | 60.2 | 48.3 | 66.4 | 66.7 | 59.2 | 60.5 |
| Phi 3 (3.8B) | 60.3 | 62.6 | 47.5 | 65.9 | 65.4 | 58.1 | 60.0 |
| LLaMA 3.1 (8B) | 58.5 | 59.2 | 39.0 | 66.0 | 66.2 | **67.6** | 59.4 |
| Mistral (7B) | 59.6 | 59.2 | 43.7 | 64.7 | 61.2 | 59.3 | 58.0 |
| Gemma 2 (9B) | 58.7 | 55.0 | 36.0 | 63.9 | 65.3 | 65.9 | 57.5 |
| DeepSeek R1 (7B) | 58.8 | 58.6 | 47.6 | 61.4 | 59.2 | 51.9 | 56.3 |
| Salamandra (7B) | 55.7 | 47.4 | 30.3 | 61.4 | 58.2 | 64.9 | 53.0 |
| EuroLLM (1.7B) | 32.6 | 24.3 | 10.6 | 16.5 | 35.7 | 48.4 | 28.0 |
| *Plurality vote* | 65.4 | 67.2 | 47.5 | 71.4 | 69.3 | 60.6 | 63.6 |
| *Oracle* | 92.1 | 97.7 | 88.0 | 97.9 | 96.4 | 95.4 | 94.6 |